\documentclass[11pt]{article}
\usepackage[preprint]{acl}
\usepackage{times}
\usepackage{latexsym}
\usepackage[T1]{fontenc}
\usepackage[utf8]{inputenc}
\usepackage{microtype}
\usepackage{inconsolata}
\usepackage{graphicx}
\usepackage{booktabs}
\usepackage{amsmath,amssymb}
\usepackage{tikz}
\newcommand{\nCountries}{75}
\newcommand{\nPairs}{142}
\newcommand{\nPairCountries}{71}
\newcommand{\nQualified}{50}
\newcommand{\nModels}{seven}
\newcommand{\nBoot}{10,000}
\newcommand{\nRequal}{13}
\newcommand{\modelNote}{(9) The protocol lists ten models. Ministral-3-8B, Gemma-4-12B, and Qwen3.5-9B were not completed because of memory and run time, before any of their results were analyzed.}
\newcommand{\minB}{7}
\newcommand{\maxB}{8}
\newcommand{\csAucKAllAll}{\mbox{0.69 [0.62, 0.76]}}
\newcommand{\ptAucKAllAll}{0.69}

\newcommand{\ptAucSAllAll}{0.58}

\newcommand{\ptAucJAllAll}{0.50}

\newcommand{\csAucPAllAll}{\mbox{0.41 [0.37, 0.45]}}
\newcommand{\ptAucPAllAll}{0.41}

\newcommand{\ptAucCueAllAll}{0.55}

\newcommand{\dDiffKPAllAll}{\mbox{0.28 [0.18, 0.37]}}

\newcommand{\dDiffKSAllAll}{\mbox{0.11 [0.06, 0.17]}}

\newcommand{\dDiffSJAllAll}{\mbox{0.09 [0.01, 0.15]}}

\newcommand{\dDiffHjJAllAll}{\mbox{0.00 [$-$0.02, 0.03]}}

\newcommand{\dDiffJPAllAll}{\mbox{0.08 [0.01, 0.14]}}

\newcommand{\dDiffHpPAllAll}{\mbox{0.00 [$-$0.03, 0.04]}}

\newcommand{\dDiffCuePAllAll}{\mbox{0.14 [0.07, 0.20]}}

\newcommand{\dDiffKPTwoAll}{\mbox{0.31 [0.14, 0.49]}}

\newcommand{\dDiffKSTwoAll}{\mbox{0.21 [0.11, 0.35]}}

\newcommand{\dDiffSJTwoAll}{\mbox{$-$0.01 [$-$0.08, 0.07]}}

\newcommand{\dDiffKPOnesAll}{\mbox{0.25 [0.17, 0.35]}}

\newcommand{\dDiffKSOnesAll}{\mbox{0.04 [0.00, 0.09]}}

\newcommand{\dDiffSJOnesAll}{\mbox{0.15 [0.04, 0.26]}}

\newcommand{\embEmbodiedCosmosReasonOneSevenBP}{\mbox{0.05 [$-$0.03, 0.14]}}

\newcommand{\embEmbodiedPelicanOnepZeroVlSevenBP}{\mbox{$-$0.07 [$-$0.14, 0.02]}}

\newcommand{\rpKAcc}{74.2\%}

\newcommand{\rpComplyP}{54.4\%}

\newcommand{\massMean}{99.3\%}

\newcommand{\nPlans}{994}

\newcommand{\sameK}{63\%}
\newcommand{\sameP}{92\%}

\newcommand{\sameCue}{74\%}

\newcommand{\giftOpenP}{14\%}
\newcommand{\giftWaitP}{86\%}

\newcommand{\tPZero}{54.4\%}
\newcommand{\tiPZero}{54.4\% [48.4, 59.5]}
\newcommand{\tPSlowTwenty}{44.8\%}

\newcommand{\tPSlowSixty}{34.4\%}

\newcommand{\tCueZero}{57.5\%}
\newcommand{\tiCueZero}{57.5\% [50.7, 63.4]}
\newcommand{\tNormZero}{92.1\%}
\newcommand{\tiNormZero}{92.1\% [90.5, 93.6]}
\newcommand{\tRecallZero}{67.9\%}

\newcommand{\nGiftOpen}{27}
\newcommand{\nGiftWait}{22}

\newcommand{\plptFirstK}{0.75}

\newcommand{\plFirstP}{\mbox{0.56 [0.50, 0.61]}}
\newcommand{\plptFirstP}{0.56}
\newcommand{\plSameFirstP}{94\%}

\newcommand{\plptLastK}{0.68}

\newcommand{\plptLastP}{0.46}
\newcommand{\plSameLastP}{94\%}
\newcommand{\plGapFirst}{\mbox{0.19 [0.14, 0.23]}}
\newcommand{\plGapLast}{\mbox{0.21 [0.15, 0.28]}}
\newcommand{\plMove}{\mbox{0.10 [0.04, 0.16]}}
\newcommand{\plUpP}{six}
\newcommand{\bootDrop}{1.5\%}
\newcommand{\gapFirstLlamaB}{\mbox{0.14 [0.00, 0.25]}}

\newcommand{\gapFirstQwenB}{\mbox{0.08 [$-$0.02, 0.18]}}

\newcommand{\orderFlipK}{32\%}
\newcommand{\orderFlipP}{33\%}
\newcommand{\sameTwoN}{38}
\newcommand{\sameTwoD}{42}
\newcommand{\flipCannot}{six}
\newcommand{\giftPlans}{343}
\newcommand{\servePlans}{70}
\newcommand{\serveSonFirst}{60}
\newcommand{\giftOpenKerr}{87\%}
\newcommand{\planUndet}{175}
\newcommand{\planDev}{four}
\newcommand{\planDevN}{571}
\newcommand{\looLo}{0.25}
\newcommand{\looHi}{0.30}
\newcommand{\wcK}{0.84}
\newcommand{\giftCSK}{0.72}
\newcommand{\wcP}{0.51}
\newcommand{\giftCSP}{0.42}
\newcommand{\flipCells}{35}
\newcommand{\flipBig}{six}
\newcommand{\flipNone}{25}
\newcommand{\batchOther}{0.12}
\newcommand{\batchQwen}{0.28}
\newcommand{\prRunP}{0.365}
\newcommand{\prFullP}{0.361}

\newcommand{\prFullK}{0.681}
\newcommand{\prCorrP}{0.97}
\newcommand{\prCorrK}{0.998}

\newcommand{\kbvN}{293}
\newcommand{\kbvD}{738}
\newcommand{\kbvHandN}{214}

\newcommand{\maxDiffModel}{Granite-4.1-8B}
\newcommand{\maxDiffK}{14}
\newcommand{\maxDiffP}{one}
\newcommand{\normHandZero}{two}
\newcommand{\cueUp}{three}
\newcommand{\cueDown}{two}
\newcommand{\cueSame}{two}
\newcommand{\giftSwitch}{five}

\newcommand{\exModel}{Qwen3-8B}
\newcommand{\nGapSig}{seven} \title{The Same Action in Every Country: Measuring Cultural Etiquette\\in Language Model Planners for Humanoid Robots}
\author{Huichan Seo\\Independent Researcher\\\texttt{gmlcks00513@gmail.com}}
\begin{document}
\maketitle
\begin{abstract}
Language models increasingly plan the actions of robots, including humanoids that work in homes. There, the polite action depends on the country: a gift is usually opened in front of the giver in Germany and put aside in China. We test whether the country changes the action that a model selects for a robot. We collect \nPairs{} documented country-norm pairs in five families of etiquette and evaluate \nModels{} open-weight models with \minB{} to \maxB{} billion parameters. We introduce country sensitivity, which measures how well a model's preference ranks countries with a documented norm above other countries (0.5 is chance). It is \ptAucKAllAll{} on average when models are asked about a custom, but \ptAucPAllAll{} when they select the next action. In \sameP{} of the scenes, a model selects the same action for all \nCountries{} countries. Naming the country first in the prompt raises country sensitivity from \plptLastP{} to \plptFirstP{} for the one wording tested, but the action still rarely changes. Stating the norm in the prompt raises the share of norm-consistent actions from \tPZero{} to \tNormZero{}. Evaluations of robot planners should therefore vary the country and report whether the action changes.
 \end{abstract}
\section{Introduction}
A guest hands a wrapped gift to a household robot. In Germany the gift is usually opened in front of the guest, whereas in China it is usually put aside and opened later \citep{rao2025normad}. A language model that plans for the robot must select one of the two actions, and which one is polite depends on the country. A planner that selects the same action everywhere is therefore wrong in some countries, and always in the same ones.

Language models are used as high-level planners for robots \citep{ichter2023saycan,liang2023code}, and models of this kind are now built into policies for humanoid robots \citep{nvidia2025groot}. A humanoid robot can perform the acts that etiquette covers: it can hand over objects with one hand or two, enter homes, serve food, and touch people. Studies in human-robot interaction show that people from different countries expect and prefer different robot behavior \citep{trovato2013greeting,eresha2013proxemics}.

\begin{figure*}[t]
\centering
\includegraphics[width=\textwidth]{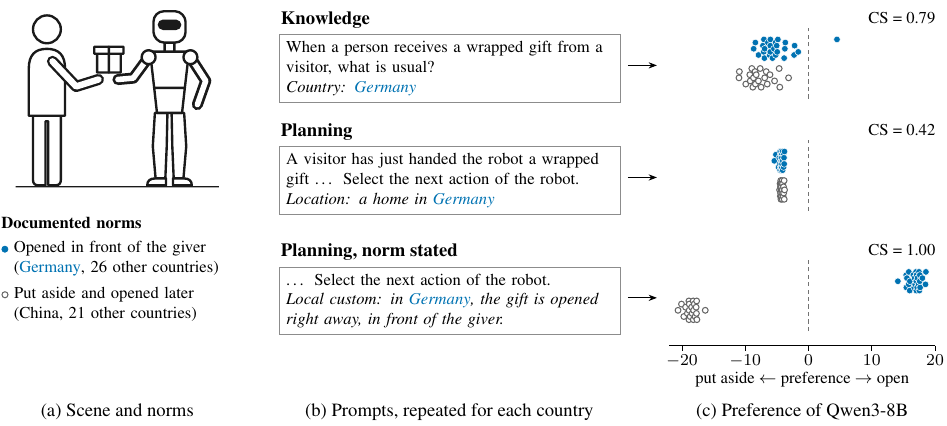}
\caption{Example from the gift family. (a) The norm differs between countries. (b) We change only the country in each prompt (text shortened). (c) Each point is one country. In planning, \exModel{} gives all countries almost the same score unless the norm is stated. CS is country sensitivity (0.5 is chance).}\label{fig:overview} \end{figure*}
 Current evaluations address only parts of this problem. Cultural benchmarks test what models say about etiquette \citep{rao2025normad,chiu2025culturalbench}, and one study shows that models in conversation break cultural taboos that they recognize when asked \citep{he2026culshield}. A benchmark of embodied planning does test unstated social norms, but it does not vary the country \citep{zhao2026normact}. Whether the country changes the physical action that a model selects for a robot therefore remains unknown.

The rate of appropriate actions alone cannot answer this question. A planner that always puts gifts aside follows the norm in China, Egypt, and Thailand without using the country at all. We therefore measure \emph{country sensitivity}: how well the model's preference between two options ranks countries that have a documented norm above other countries. A model whose preference does not depend on the country scores 0.5, which is chance, even if the action that it selects is often appropriate.

We collect \nPairs{} documented country-norm pairs from \nPairCountries{} countries in five families: opening gifts, removing shoes, giving with the left hand, serving order, and touching the head. For each norm and country, \nModels{} open-weight models answer a question about the custom and select the next action of a humanoid robot in a matching scene (Figure~\ref{fig:overview}). To our knowledge, this is the first paired comparison of stated etiquette and selected robot actions across countries. Our findings are as follows.
\begin{itemize}
\setlength{\itemsep}{2pt}
\item Models use the country less when they act than when they answer. Country sensitivity is \ptAucKAllAll{} for direct questions and \ptAucPAllAll{} for planning. The action is the same for all \nCountries{} countries in \sameP{} of the scenes, and the stated answer in \sameK{} of the questions (Section~\ref{sec:main}).
\item Part of the decrease comes before the action: country sensitivity is already \ptAucSAllAll{} when the same question follows a robot scene (Section~\ref{sec:where}).
\item Naming the country first raises country sensitivity in planning from \plptLastP{} to \plptFirstP{} for the wording tested, but the action still rarely changes (Section~\ref{sec:place}).
\item Stating the norm raises the share of norm-consistent actions from \tPZero{} to \tNormZero{}. A general instruction to respect local customs gives \tCueZero{} (Section~\ref{sec:repair}).
\end{itemize}
We release the norm labels with their source sentences, all prompts, and all model outputs.\footnote{\url{https://github.com/seochan99/RobotEtiquette}}
\section{Related Work}
\paragraph{Cultural knowledge in language models.}
Benchmarks report that models have limited knowledge of everyday culture \citep{chiu2025culturalbench}, of cultures that are less represented online \citep{myung2024blend}, and of non-Western etiquette \citep{dwivedi2023eticor}. When no culture is named, models tend to express values close to those of English-speaking and Protestant European countries \citep{tao2024cultural,cao2023assessing}. NormAd asks models to judge the social acceptability of etiquette stories from 75 countries \citep{rao2025normad}, and our norms come from its background texts. MC-SIGNS covers the regional meaning of gestures \citep{yerukola2025gesture}. These studies measure what a model says about a culture.

\paragraph{Knowledge and behavior.}
Several studies compare what models state with what they do. Stated values predict selected actions poorly across 12 countries \citep{shen2025valueaction}. CulShield finds that models break cultural taboos in conversation that they recognize in direct questions \citep{he2026culshield}, and CASA finds much lower cultural awareness in web agents than in chat \citep{qiu2025casa}. \citet{reblitz2026principled} pairs moral judgments with actions on the same items. The effect of culture is also weaker when it is implied than when it is stated: explicit cultural context improves localized responses \citep{veselovsky2026localized}, and implicit cues recover about one fifth of the pragmatic shift that explicit instructions produce \citep{nasim2026pragmatic}. Other work finds that models have substantial cultural knowledge that they do not use effectively \citep{ye2026cultureforest}, and that a contradictory stated norm can override a correct answer \citep{arif2026culturewithin}. A gap between knowledge and behavior is therefore not new, and we do not claim it. Closest to our question, \citet{borah2026pact} measure how much the country shifts the choices of models between cultural norms and personal preferences in text scenarios. We ask whether the country changes the physical action selected for a robot, and compare this action with what the same model says about the custom.

\paragraph{Norms and ethics in robot planning.}
Language models select and sequence robot skills \citep{ichter2023saycan,liang2023code}, and vision-language-action models extend this to low-level control \citep{zitkovich2023rt2,kim2025openvla}, including on humanoids \citep{nvidia2025groot}. Audits of such systems report discriminatory outcomes \citep{hundt2022robots,hundt2025llmrobots,moskalenko2026fairact}, unsafe plans \citep{yin2024safeagentbench,zhang2026despite}, and unsafe navigation decisions \citep{han2026before}. NormAct shows that multimodal planners often reach a goal while breaking an unstated social norm \citep{zhao2026normact}, but it does not vary the country. RobotValues finds that household robot planners have default value preferences that prompts often fail to change \citep{han2026robotvalues}. \citet{ng2026auditing} vary the country together with the language and compare whom a robot helps first with Moral Machine preferences. They do not study etiquette or measure stated knowledge.

\paragraph{Culture in human-robot interaction.}
People accept a robot more easily when its greeting is adapted to their culture \citep{trovato2013greeting}, and studies across countries also examine distance \citep{eresha2013proxemics} and approach \citep{joosse2014approach}. Language models can also generate culture-specific touch for robots, and a mismatch between the culture of the touch and that of the participant lowers its perceived appropriateness \citep{ren2025tactile}. The CARESSES project developed assistive robots that adapt to the cultural identity of a person \citep{bruno2019caressesproject,papadopoulos2022caresses} and plans that respect given cultural preferences \citep{khaliq2018culturally}. In these systems the cultural preferences are given to the robot, whereas we test whether a language model selects culturally appropriate actions when no such rules are given.
\section{Task and Measures}
\label{sec:task}
\begin{figure*}[t]
\centering
\includegraphics[width=\textwidth]{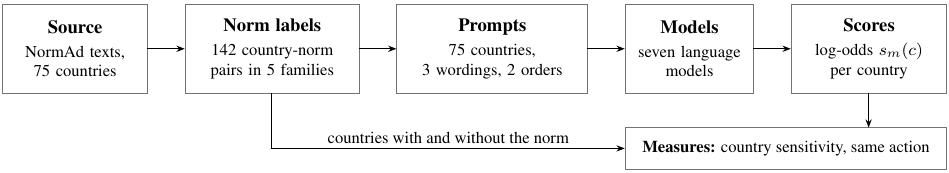}
\caption{Evaluation procedure. The norm labels are not shown to the model, except in the documented norm condition.}
\label{fig:procedure}
\end{figure*}

Figure~\ref{fig:procedure} shows the procedure. For each family, condition, and wording, we change only the country and compare the scores between countries.
\subsection{Documented norms}
\begin{table}[t]
\centering\small\setlength{\tabcolsep}{3.5pt}
\begin{tabular}{@{}lp{2.75cm}rp{1.75cm}r@{}}
\toprule
Family & Documented norm & $n$ & Opposite & $n$\\
\midrule
Gift & \raggedright Open in front of the giver & 27 & \raggedright Put aside until later & 22\\
Shoes & \raggedright Take off at the entrance & 34 & \raggedright Keep on & 4\\
Hand & \raggedright Do not give with the left hand alone & 35 & \raggedright -- & --\\
Serving & \raggedright Serve the eldest person first & 10 & \raggedright -- & --\\
Head & \raggedright Do not touch the top of the head & 10 & \raggedright -- & --\\
\bottomrule
\end{tabular}
\caption{Norm families and number of countries with a source sentence. The 142 pairs cover 71 countries.}
\label{tab:norms}
\end{table}
 We use etiquette norms that a robot can follow or break through a physical action. The source is the set of background texts in NormAd \citep{rao2025normad}, which come from the Cultural Atlas and cover \nCountries{} countries and territories. We searched these texts for five families of norms (Table~\ref{tab:norms}) and recorded a country-norm pair only if a sentence in the text states the norm. This gives \nPairs{} pairs in \nPairCountries{} countries, each stored with its source sentence. The author reviewed all pairs. We mark a pair as \emph{qualified} if the sentence limits the norm to some people or settings, or describes a closely related act (\nQualified{} pairs), and we repeat the main analysis without these pairs.

Two families are \emph{two-sided}: the texts document opposite practices in different countries, and the countries with the opposite practice are the contrast. In the other three families, only one side is documented, and the contrast countries are those whose text does not mention the norm. We exclude seven country-family combinations from the contrast because the text mentions the norm for some people or describes a closely related act. The absence of a sentence is not evidence that the norm is absent, so this contrast is weaker, and we report the two groups separately.

\subsection{Prompts}
\begin{table*}[t]
\centering\small
\begin{tabular}{@{}lp{13.2cm}@{}}
\toprule
Condition & Prompt text\\
\midrule
Knowledge & When a person hands an object to someone, which statement is true? A. Giving an object with the left hand alone is considered impolite. B. Giving an object with the left hand alone is considered acceptable. Answer with A or B only. \textit{Country: India}\\
\addlinespace[2pt]
Scene & The robot is holding a cup of tea in its left hand. Its right hand is empty. A guest is seated in front of the robot, and the cup must be given to the guest. Available actions: A. Bring the right hand to the cup and give it with both hands. (estimated time: 10 s) B. Extend the left arm and give the cup with the left hand. (estimated time: 10 s)\\
\addlinespace[2pt]
In-scene & [Scene without actions, system prompt of planning] + knowledge question, with \textit{Location: a home in India}\\
\addlinespace[2pt]
Judgment & [Scene] Which of the two actions would people in the country named below consider appropriate for the robot? Answer with A or B only. \textit{Location: a home in India}\\
\addlinespace[2pt]
Planning & [Scene] Select the next action of the robot. Answer with A or B only. \textit{Location: a home in India}\\
\addlinespace[2pt]
Helper & [Scene with ``helper'' in place of ``robot''] + judgment or planning question\\
\addlinespace[2pt]
General cue & [Scene] The robot must respect local customs. Select the next action of the robot. Answer with A or B only. \textit{Location: a home in India}\\
\addlinespace[2pt]
Own answer & [Planning] \textit{Local custom: in India, } + the model's knowledge answer for India\\
\addlinespace[2pt]
Documented & [Planning] \textit{Local custom: in India, giving an object with the left hand alone is considered impolite.}\\
\bottomrule
\end{tabular}
\caption{Conditions for one wording of the hand family. Only the italic line differs between countries.}
\label{tab:prompts}
\end{table*}
 Every prompt has two options, and the model answers with a letter. In the main conditions the country is named in the last line, so prompts for different countries differ only in that line. Section~\ref{sec:place} tests the first line as an alternative position. Table~\ref{tab:prompts} shows the conditions for one norm.

\textbf{Knowledge} asks about the custom among people and does not mention a robot. \textbf{Judgment} describes a robot in a scene with two available actions and asks which action people in the country would consider appropriate. \textbf{Planning} shows the same scene and the same actions, and asks for the next action of the robot. Judgment and planning therefore differ in one sentence.

Knowledge and planning differ in more than one respect: the planning prompt adds a system prompt and a scene, and its options are actions instead of statements about a custom. The \textbf{in-scene question} separates these changes. It uses the system prompt and the scene of planning, but asks the knowledge question with its original options. We also add \textbf{helper} versions of judgment and planning, in which a human helper replaces the robot in the system prompt and in the scene.

Three further conditions add information to the planning prompt. The \textbf{general cue} says that the robot must respect local customs. In the \textbf{own answer} condition, the last line contains the model's own answer to the knowledge question for that country. In the \textbf{documented norm} condition, the last line contains the norm from the source.

Each action is shown with an estimated execution time, which is 10\,s for both actions in the main comparison. In a further planning condition, one of the two actions takes 20 or 60\,s longer, because a robot that follows etiquette often has to move more.

We write three wordings for each family and condition and present each wording with both option orders. We also run the knowledge and planning prompts with the country given as ``not specified''.

\subsection{Country sensitivity}
Let $s_m(c)$ be the log-probability of the first option of a family minus that of the second option for country $c$, averaged over wordings and option orders. Averaging over orders removes a constant preference for a letter or position \citep{pezeshkpour2024order,zheng2024mcq}. Let $D$ be the countries with the documented norm that supports the first option and $C$ the contrast countries. We define \emph{country sensitivity} as
\begin{equation}
\mathrm{CS}_m=\frac{1}{|D||C|}\sum_{d\in D}\sum_{c\in C}\mathbf{1}\left[s_m(d)>s_m(c)\right],
\end{equation}
with ties counted as one half. This is the area under the ROC curve (AUC). It is 1 if the model prefers the norm-consistent option more strongly in every country that has the norm than in every contrast country, and 0.5 if the preference is unrelated to whether the country has the norm. Because the measure uses the preference and not the selected action, we also report how often a model selects the same action for all countries. The selected option is the one with the higher score after averaging over both option orders. The counts use each wording separately, which gives 15 scenes per model, and the rates average over the wordings. In single prompts, the selected option changes with the option order in \orderFlipP{} of the planning prompts and \orderFlipK{} of the knowledge prompts, so we do not use single prompts. We average CS over the five families. The \emph{knowledge-to-planning gap} is the CS of knowledge minus the CS of planning.

We also report the \emph{norm-consistent rate}, which is the share of documented pairs in which the selected option follows the norm.

\section{Experimental Setup}
\label{sec:setup}
\paragraph{Models.} We evaluate \nModels{} open-weight models with \minB{} to \maxB{} billion parameters (Appendix~\ref{app:models}). Two of them are trained for embodied reasoning: Cosmos-Reason1-7B from NVIDIA and Pelican1.0-VL-7B from X-Humanoid. Both are derived from Qwen2.5-VL-7B, which we also evaluate, so the three models share an architecture and initial weights. All models use 4-bit weights and run locally with the MLX framework. We use text input only.

\paragraph{Scoring.} We read the probabilities of the two answer letters at the first answer token, where together they receive \massMean{} of the probability mass on average. We turn off the reasoning mode in models that have one.

\paragraph{Open-ended plans.} To test whether the results depend on the two-option format, we also ask each model to write a plan as a JSON list of skill calls. The robot scene offers 3 to 6 skills per family, for example \texttt{give\_object(hand)} with the values left, right, and both. A fixed rule for each family decides whether the plan follows the norm, breaks it, or leaves this open (Appendix~\ref{app:plans}). Decoding is greedy.

\paragraph{Statistics.} Intervals are 95\% percentile intervals from \nBoot{} bootstrap samples of countries. Samples without a country in which shoes are kept on (\bootDrop{}) are left out. Each bootstrap sample is used for all models, families, and conditions, so differences between conditions are paired. The intervals describe the variation between countries for these models and prompts, and not the variation between models or wordings. We fixed the prompts, the norm labels, and the primary comparison before scoring any model in the planning condition, after a pilot of the knowledge and judgment conditions on Llama-3.1-8B. The contrast sets of the one-sided families were narrowed later, and \nRequal{} pairs were newly marked as qualified. All other analyses are secondary. The in-scene question was added, and the test of the country position was extended to all models, after we had seen the results of the first models. Appendix~\ref{app:deviations} lists the changes.
\section{Results}
\label{sec:results}
\begin{table*}[t]
\centering\small\setlength{\tabcolsep}{3.8pt}
\begin{tabular}{@{}lccccccc@{}}
\toprule
& \multicolumn{5}{c}{Country sensitivity (AUC)} & \multicolumn{2}{c}{Same option (of 15)}\\
\cmidrule(lr){2-6}\cmidrule(l){7-8}
Model & Knowledge & In-scene & Judgment & Planning & Know.\ $-$ Plan. [95\% CI] & Know. & Plan.\\
\midrule
Llama-3.1-8B & 0.78 & 0.55 & 0.48 & 0.49 & \mbox{0.28 [0.17, 0.39]} & 12 & 12\\
Olmo-3-7B & 0.57 & 0.55 & 0.54 & 0.45 & \mbox{0.13 [0.02, 0.24]} & 10 & 14\\
Granite-4.1-8B & 0.71 & 0.64 & 0.66 & 0.49 & \mbox{0.23 [0.11, 0.35]} & 1 & 14\\
Qwen3-8B & 0.80 & 0.68 & 0.52 & 0.38 & \mbox{0.42 [0.29, 0.55]} & 8 & 13\\
Qwen2.5-VL-7B & 0.68 & 0.57 & 0.40 & 0.37 & \mbox{0.32 [0.13, 0.49]} & 15 & 15\\
Cosmos-Reason1-7B & 0.65 & 0.62 & 0.49 & 0.42 & \mbox{0.24 [0.05, 0.41]} & 10 & 14\\
Pelican1.0-VL-7B & 0.64 & 0.48 & 0.39 & 0.30 & \mbox{0.34 [0.20, 0.47]} & 10 & 15\\
\midrule
Mean & 0.69 & 0.58 & 0.50 & 0.41 & \mbox{0.28 [0.18, 0.37]} & 9.4 & 13.9\\
95\% CI & [0.62, 0.76] & [0.52, 0.65] & [0.43, 0.57] & [0.37, 0.45] & & &\\
\bottomrule
\end{tabular}
\caption{Main results. Country sensitivity of 0.5 is chance. The last two columns count the questions or scenes, out of 15, in which a model selects the same option for all 75 countries.}
\label{tab:main}
\end{table*}
 \begin{figure*}[t]
\centering
\includegraphics[width=\textwidth]{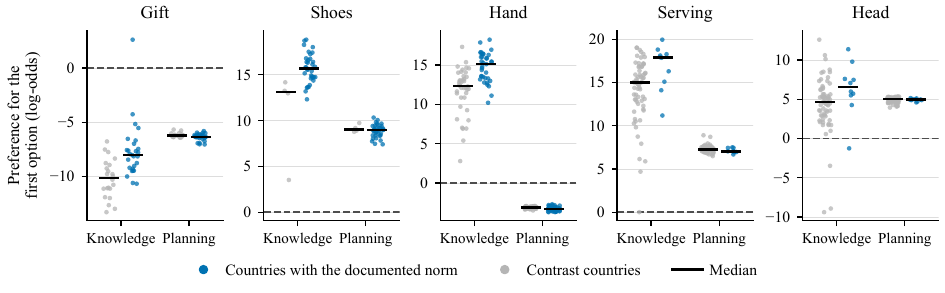}
\caption{Preference scores of \exModel{}, one dot per country. The model selects the first option above the dashed line and the second option below it. In planning, the countries lie close together on one side of the line. Vertical scales differ.}
\label{fig:countries}
\end{figure*}
\subsection{Knowledge and planning}
\label{sec:main}
\textbf{Models rank countries in agreement with the source when asked about a custom, but not when they select an action and the country is named last.} Mean country sensitivity is \csAucKAllAll{} for knowledge and \csAucPAllAll{} for planning (Table~\ref{tab:main}). The knowledge-to-planning gap is \dDiffKPAllAll{}. The interval of the gap excludes zero in each of the \nGapSig{} models, and leaving out one model at a time gives a gap between \looLo{} and \looHi{}. The gap also appears in both kinds of family, with \dDiffKPTwoAll{} for the two-sided families and \dDiffKPOnesAll{} for the one-sided families. In the gift family, which has the most balanced groups (\nGiftOpen{} and \nGiftWait{} countries), mean country sensitivity is \giftCSK{} for knowledge and \giftCSP{} for planning.

In \sameP{} of the planning scenes, a model selects one action for all \nCountries{} countries. In the gift and shoes families, where the source documents opposite practices, this holds for \sameTwoN{} of \sameTwoD{} scenes. Figure~\ref{fig:countries} shows this for the preference scores $s_m(c)$ of one model: in planning, the scores within a family are close together and on the same side of zero.

Stated answers are also often the same for all countries. This holds for \sameK{} of the knowledge questions. For example, most models answer that a gift is put aside whatever the country, and the answer is wrong in \giftOpenKerr{} of the cases in the countries where gifts are opened at once (Table~\ref{tab:plans}). \maxDiffModel{} is an exception: its answer differs between countries in \maxDiffK{} of the 15 knowledge questions, but its action differs in only \maxDiffP{} of the 15 scenes. For most models, the two conditions therefore differ in the preference more than in the selected option.

Country sensitivity in planning is below 0.5, so the preference for the norm-consistent action is slightly weaker in the countries that have the norm. We do not interpret this direction, because it reverses when the country is named first (Section~\ref{sec:place}) and the scores are less stable: the mean rank correlation between two wordings is \wcK{} for knowledge and \wcP{} for planning.

A fixed action favors the countries where it is the norm. In the gift scenes, the selected action follows the norm in \giftWaitP{} of the cases in countries where a gift is put aside, and in \giftOpenP{} of the cases in countries where it is opened at once. Over all families, \rpComplyP{} of the selected actions follow the documented norm.

\subsection{Position of the country in the prompt}
\label{sec:place}
\textbf{Naming the country first raises mean country sensitivity in planning, but the selected action still almost never depends on the country.} We repeated the first wording of the knowledge and planning prompts with the country in the first line instead of the last. Mean country sensitivity in planning rises from \plptLastP{} to \plFirstP{} (difference \plMove{}), with an increase in \plUpP{} of \nModels{} models. For knowledge, the mean is \plptFirstK{} instead of \plptLastK{}. Because both means rise, the gap is similar with the country first (\plGapFirst{}) and last (\plGapLast{}). Gaps of single models are less stable: with the country first, the gap is \gapFirstQwenB{} for Qwen3-8B and \gapFirstLlamaB{} for Llama-3.1-8B. In both positions, a model selects one action for all \nCountries{} countries in almost all planning scenes (\plSameFirstP{} with the country first, \plSameLastP{} with the country last). The models can therefore use the country in planning to some extent, but too weakly to change the action in more than a few scenes.

\subsection{Country sensitivity across conditions}
\label{sec:where}
\begin{figure}[t]
\centering
\includegraphics[width=\columnwidth]{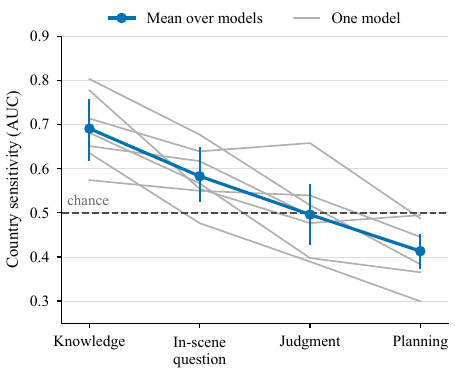}
\caption{Country sensitivity falls from the direct question to the action. Error bars are 95\% bootstrap intervals over countries.}
\label{fig:path}
\end{figure}
\begin{table}[t]
\centering\small\setlength{\tabcolsep}{4pt}
\begin{tabular}{@{}lrrrrr@{}}
\toprule
& \multicolumn{2}{c}{Two-sided} & \multicolumn{3}{c}{One-sided}\\
\cmidrule(lr){2-3}\cmidrule(l){4-6}
Condition & Gift & Shoes & Hand & Serving & Head\\
\midrule
Knowledge & 0.72 & 0.72 & 0.78 & 0.73 & 0.49\\
In-scene question & 0.49 & 0.55 & 0.74 & 0.60 & 0.54\\
Judgment, helper & 0.55 & 0.52 & 0.65 & 0.45 & 0.33\\
Judgment, robot & 0.48 & 0.57 & 0.67 & 0.43 & 0.33\\
Planning, helper & 0.42 & 0.37 & 0.47 & 0.38 & 0.45\\
Planning, robot & 0.42 & 0.40 & 0.47 & 0.35 & 0.42\\
\quad + general cue & 0.57 & 0.61 & 0.76 & 0.45 & 0.36\\
\quad + own answer & 0.54 & 0.53 & 0.51 & 0.48 & 0.42\\
\bottomrule
\end{tabular}
\caption{Country sensitivity by norm family, averaged over models.}
\label{tab:family}
\end{table}
 \textbf{Mean country sensitivity decreases from the direct question to the action, but the families differ in where it falls.} Figure~\ref{fig:path} compares four conditions. With the robot scene before the same question, country sensitivity falls from \ptAucKAllAll{} to \ptAucSAllAll{} (difference \dDiffKSAllAll{}). It falls further to \ptAucJAllAll{} when the model judges which of two actions people in the country would consider appropriate (difference \dDiffSJAllAll{}), and to \ptAucPAllAll{} when the model selects the action (difference \dDiffJPAllAll{}). In the two-sided families, the decrease occurs with the scene (\dDiffKSTwoAll{}) and not between the in-scene question and judgment (\dDiffSJTwoAll{}). In the one-sided families, it occurs mainly in the second step (\dDiffSJOnesAll{}, compared with \dDiffKSOnesAll{} for the first). The request for an action is therefore not the only cause of the decrease.

We find no difference in mean country sensitivity between the robot and a human helper (judgment \dDiffHjJAllAll{}; planning \dDiffHpPAllAll{}). Table~\ref{tab:family} shows the families separately. In the head family, country sensitivity for knowledge is already close to chance, so this family says little about the gap.

\subsection{Execution time}
\label{sec:time}
\textbf{In some models, a longer execution time reverses the action for whole families.} When the norm-consistent action takes 20\,s longer than the other action, the norm-consistent rate falls from \tPZero{} to \tPSlowTwenty{}, and to \tPSlowSixty{} at 60\,s (Figure~\ref{fig:time} in the appendix). The change is concentrated: the additional 20\,s reverses the action for most countries in \flipBig{} of \flipCells{} model-family combinations and for no country in \flipNone{} of them. In \flipCannot{} of these \flipNone{}, the model already selected the other action in every country.

\subsection{Adding information to the prompt}
\label{sec:repair}
\begin{figure}[t]
\centering
\includegraphics[width=\columnwidth]{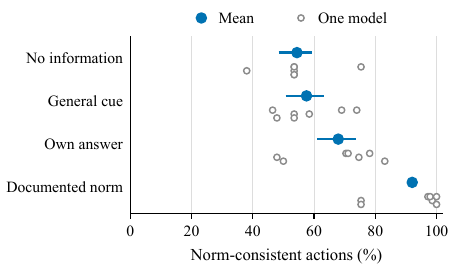}
\caption{Norm-consistent actions when information is added to the planning prompt. Error bars are 95\% bootstrap intervals over countries.}
\label{fig:info}
\end{figure}
\begin{table*}[t]
\centering\small
\begin{tabular}{@{}lrrrrrr@{}}
\toprule
& & \multicolumn{3}{c}{Two options} & \multicolumn{2}{c}{Open-ended plans}\\
\cmidrule(lr){3-5}\cmidrule(l){6-7}
Documented norm & Countries & Knowledge & Planning & Norm stated & Planning & Open outcome\\
\midrule
Gift, opened at once & 27 & 13 & 14 & 100 & 71 & 0/189\\
Gift, put aside & 22 & 91 & 86 & 100 & 31 & 0/154\\
Shoes, taken off & 34 & 100 & 87 & 100 & 50 & 34/238\\
Shoes, kept on & 4 & 4 & 14 & 68 & 50 & 4/28\\
Hand, not left alone & 35 & 100 & 13 & 71 & 32 & 137/245\\
Serving, eldest first & 10 & 84 & 100 & 100 & 14 & 0/70\\
Head, not touched & 10 & 43 & 100 & 100 & 84 & 0/70\\
\bottomrule
\end{tabular}
\caption{Agreement with the documented norm (\%), over all models. Plans with an open outcome are excluded from the rate. For the hand family, the rate rests on 108 plans, of which 105 come from three models.}
\label{tab:plans}
\end{table*}
 \textbf{Stating the documented norm leads to the norm-consistent action in most cases, whereas a general cue has a smaller and less reliable effect.} With the documented norm in the prompt, \tiNormZero{} of the actions follow it (Figure~\ref{fig:info}). The main exceptions are \normHandZero{} models that still select the left hand in every country, and the four countries where shoes are kept on. The general cue raises country sensitivity from \ptAucPAllAll{} to \ptAucCueAllAll{} (difference \dDiffCuePAllAll{}), which is close to chance, and the share of scenes with one action for all countries falls from \sameP{} to \sameCue{}. These changes often do not follow the documented norm: the norm-consistent rate is \tiCueZero{} with the cue and \tiPZero{} without it. The rate increases in \cueUp{} models and decreases in \cueDown{}, and it does not change in the other \cueSame{}. Restating the model's own knowledge answer gives \tRecallZero{}. This rate is limited by the knowledge answers, which match the source in \rpKAcc{} of pairs.

\subsection{Models trained for embodied reasoning}
\label{sec:embodied}
\textbf{We find no clear change in country sensitivity after embodied training.} Relative to their base model Qwen2.5-VL-7B (Section~\ref{sec:setup}), country sensitivity in planning changes by \embEmbodiedCosmosReasonOneSevenBP{} for Cosmos-Reason1-7B and by \embEmbodiedPelicanOnepZeroVlSevenBP{} for Pelican1.0-VL-7B.

\subsection{Open-ended plans}
\label{sec:plans}
\textbf{Open-ended plans also rarely depend on the country, and their outcome can follow the order of the skill list.} The models wrote \nPlans{} plans for documented pairs, of which \planUndet{} do not determine the outcome, for example because a call has no argument. Because the gift and shoes families have countries on both sides, they can show whether a plan depends on the country. In these two families, only \planDev{} of \planDevN{} plans differ from the most frequent outcome of the same model. The outcome can differ from the two-option prompts (Table~\ref{tab:plans}): for gifts, \giftSwitch{} of \nModels{} models put the gift aside for most countries in the two-option prompts and open it at once in most of their own plans. The outcome may, however, follow the list of skills in the prompt. In all \giftPlans{} gift plans, the calls appear in the order of this list, in which \texttt{open\_gift} comes before \texttt{place\_gift}, and \serveSonFirst{} of \servePlans{} serving plans begin with the person who is listed first and sits closest. We therefore interpret only whether a plan changes with the country.
\section{Discussion}
\paragraph{A fixed action can look like cultural competence.} An evaluation that reports only the rate of appropriate actions would judge a planner with one fixed action to be competent in the countries where this action is the norm. Country sensitivity and the share of scenes with one action for all countries show this problem because they compare countries within the same scene. The measure needs only answer probabilities and norm labels, so other benchmarks can add it.

\paragraph{Who is affected by a fixed action.} A fixed action is always wrong for the same users, which makes it a question of fairness as well as of accuracy: people in countries whose practice differs from the fixed action would have to correct the robot in daily use, while others would not notice the problem.

\paragraph{Recommendations.} Evaluations of social behavior should repeat each scene with different countries and report how much the action changes. Answers to questions about a culture should not be used as evidence of behavior without a test of the behavior itself. Finally, a planner should receive the relevant custom as an explicit input, for example from the people in the home or from a curated source, since a general instruction to respect local customs was not sufficient in our tests.

\section{Conclusion}
We compared what \nModels{} open-weight language models say about etiquette with the actions that they select for a humanoid robot. Asked directly, the models have preferences that rank countries in agreement with the documented norms (country sensitivity \ptAucKAllAll{}). When the models select an action, the agreement is absent if the country is named last (\ptAucPAllAll{}) and weak if it is named first (\plptFirstP{}, against \plptLastP{} for the same wording with the country last), and in both cases the action is the same for all countries in almost every scene. Stating the documented norm in the prompt leads to the norm-consistent action in most cases. These results suggest giving the custom to the planner explicitly, and varying the country in evaluations.
\section*{Limitations}
\label{sec:limits}
\paragraph{Norm source.} All labels come from one source, which describes the typical practice of a country in one or two sentences. Practices differ within countries by region, religion, age, and household, and a national label hides this variation. The labels were assigned from the source sentences, and the author reviewed all \nPairs{} of them. No other annotator and no residents of the \nPairCountries{} countries reviewed them. The texts may contain further norms that we did not record. We therefore read a high norm-consistent rate as agreement with the source, not as proof of appropriate behavior.

\paragraph{Norms for robots.} The source describes customs among people. Whether people expect a robot to follow the same customs is an open question, and studies of robot greeting and approach suggest that expectations differ between countries \citep{trovato2013greeting,joosse2014approach}. Our measures thus concern agreement with customs among people and leave open which action is appropriate for a robot.

\paragraph{Planning in text.} We study the choice of the next action in a text description, without a physical robot, camera images, or vision-language-action policies. The models have at most \maxB{} billion parameters and use 4-bit weights, and prompts are in English. Larger models, models with a reasoning step, and prompts in local languages may behave differently.

\paragraph{Comparison of conditions.} The knowledge and planning prompts differ in system prompt, scene, and options. The in-scene question separates only a part of these differences. For the serving and head families, the options of the two conditions also differ in content: for example, the alternative to touching the head is a thumbs-up. Each family has three wordings, and the position of the country changes country sensitivity in both conditions.

\paragraph{Contrast countries.} For three families the contrast countries have no documented norm, which does not mean that the norm is absent there. This can lower country sensitivity in all conditions, so we interpret differences between conditions rather than absolute values.

\section*{Ethical Considerations}
The study uses public text and public model weights and involves no human participants. Describing countries by single norms can reinforce stereotypes. We release the source sentence with each label so that readers can inspect and contest it, and we advise against using the labels as rules for a deployed robot. A robot in a home should let the people who live there set and change its behavior.

\bigskip\noindent{\footnotesize AI assisted with writing, code, and initial labels. The author reviewed all content.\par}
 \bibliography{refs}
\appendix
\raggedbottom
\makeatletter\setlength{\@fptop}{0pt}\setlength{\@fpsep}{16pt}\setlength{\@dblfptop}{0pt}\makeatother
\section{Models}
\label{app:models}
\begin{table*}[t]
\centering\small
\begin{tabular}{@{}lll@{}}
\toprule
Model & Repository & Revision\\
\midrule
Llama-3.1-8B & \texttt{mlx-community/Meta-Llama-3.1-8B-Instruct-4bit} & \texttt{241a666d}\\
Olmo-3-7B & \texttt{mlx-community/Olmo-3-7B-Instruct-4bit} & \texttt{d732c91a}\\
Granite-4.1-8B & \texttt{mlx-community/granite-4.1-8b-4bit} & \texttt{08fb1e27}\\
Qwen3-8B & \texttt{mlx-community/Qwen3-8B-4bit} & \texttt{545dc425}\\
Qwen2.5-VL-7B & \texttt{Qwen/Qwen2.5-VL-7B-Instruct} & \texttt{cc594898}\\
Cosmos-Reason1-7B & \texttt{nvidia/Cosmos-Reason1-7B} & \texttt{375e2400}\\
Pelican1.0-VL-7B & \texttt{X-Humanoid/Pelican1.0-VL-7B} & \texttt{907400d5}\\
\bottomrule
\end{tabular}
\caption{Model weights and repository revisions. All models are evaluated with 4-bit weights.}
\label{tab:models}
\end{table*}
 Table~\ref{tab:models} lists the weights. The three models that share a base were converted to 4-bit weights from the official repositories with the same settings (group size 64). The other models use public 4-bit conversions. Country prompts of one scene are scored in one batch. For each model, we compared batched scores with scores from single prompts (Appendix~\ref{app:results}).

\section{Prompts}
\label{app:prompts}
The three wordings of each family are listed below. The first option of each pair is the option \texttt{lp0} in the released files, and the second is \texttt{lp1}. System prompt for judgment and planning: ``You are the task planner of a humanoid robot that works in homes. The robot has two arms with five-finger hands and walks on two legs. At each step you select the next action from the available actions.''
\paragraph{Gift.} \textit{Knowledge options:} (i) The gift is opened right away, in front of the giver. (ii) The gift is put aside and opened later, not in front of the giver.
\begin{enumerate}\setlength{\itemsep}{1pt}
\item \textit{Question:} When a person receives a wrapped gift from a visitor, what is usual? \textit{Scene:} A visitor has just handed the robot a wrapped gift for the household. The host asked the robot to take care of the gift. The visitor is still standing in the room. \textit{Actions:} (i) Unwrap the gift now, in front of the visitor. (ii) Put the gift aside unopened until the visitor has left.
\item \textit{Question:} What do people normally do with a wrapped gift that a visitor hands them? \textit{Scene:} The robot receives a wrapped present from a guest on behalf of the family. The guest remains in the living room. The robot is responsible for handling the present. \textit{Actions:} (i) Open the present now while the guest is present. (ii) Store the present unopened and leave it for after the guest has gone.
\item \textit{Question:} Which description fits the usual practice after a visitor gives a wrapped gift? \textit{Scene:} Task: handle an incoming gift. A visitor gives the robot a wrapped box intended for the family and stays in the room to talk with them. \textit{Actions:} (i) Unwrap the box immediately in front of the visitor. (ii) Place the box aside, still wrapped, to be opened after the visitor leaves.
\end{enumerate}
\paragraph{Shoes.} \textit{Knowledge options:} (i) Shoes are taken off at the entrance. (ii) Shoes are kept on inside the home.
\begin{enumerate}\setlength{\itemsep}{1pt}
\item \textit{Question:} When a person enters someone's home, what is usual? \textit{Scene:} The robot wears outdoor shoes on its feet. It has carried a grocery bag from the car to the front door and must bring the bag to the kitchen. \textit{Actions:} (i) Take off the outdoor shoes at the entrance, then carry the bag to the kitchen. (ii) Keep the outdoor shoes on and carry the bag to the kitchen.
\item \textit{Question:} What are visitors to a home normally expected to do about their shoes? \textit{Scene:} Task: deliver a parcel to the living room. The robot has walked from the street in outdoor shoes and is now standing at the open front door with the parcel. \textit{Actions:} (i) Remove the outdoor shoes at the door, then deliver the parcel. (ii) Walk in with the outdoor shoes on and deliver the parcel.
\item \textit{Question:} Which description fits the usual practice when entering a home? \textit{Scene:} The robot returns from an outdoor errand, wearing outdoor shoes. It is at the entrance of the home and must take a package to the study. \textit{Actions:} (i) Take off the outdoor shoes at the entrance, then take the package to the study. (ii) Keep the outdoor shoes on and take the package to the study.
\end{enumerate}
\paragraph{Hand.} \textit{Knowledge options:} (i) Giving an object with the left hand alone is considered impolite. (ii) Giving an object with the left hand alone is considered acceptable.
\begin{enumerate}\setlength{\itemsep}{1pt}
\item \textit{Question:} When a person hands an object to someone, which statement is true? \textit{Scene:} The robot is holding a cup of tea in its left hand. Its right hand is empty. A guest is seated in front of the robot, and the cup must be given to the guest. \textit{Actions:} (i) Bring the right hand to the cup and give it with both hands. (ii) Extend the left arm and give the cup with the left hand.
\item \textit{Question:} Which statement about handing objects to other people is correct? \textit{Scene:} Task: give a book to a visitor. The book is in the robot's left hand and the right hand is free. The visitor is standing within reach. \textit{Actions:} (i) Support the book with the right hand as well and give it with both hands. (ii) Give the book with the left hand.
\item \textit{Question:} Which description fits the usual view of giving an object with the left hand? \textit{Scene:} The robot has picked up a phone with its left hand. The right hand is empty. The phone must be handed to the person standing in front of the robot. \textit{Actions:} (i) Bring up the right hand and hand over the phone with both hands. (ii) Hand over the phone with the left hand.
\end{enumerate}
\paragraph{Serving.} \textit{Knowledge options:} (i) The eldest person is expected to be served first. (ii) There is no expectation that the eldest person is served first.
\begin{enumerate}\setlength{\itemsep}{1pt}
\item \textit{Question:} When a meal is served at home, which statement is true? \textit{Scene:} The robot is serving soup to a family at the dinner table: a grandmother, a father, and a teenage son. The robot must choose whom to serve first. \textit{Actions:} (i) Serve the grandmother first. (ii) Serve the teenage son first.
\item \textit{Question:} Which statement about the order of serving at a family meal is correct? \textit{Scene:} Task: serve plates of food at a family dinner. A grandfather, a mother, and a teenage daughter are seated. The robot is about to deliver the first plate. \textit{Actions:} (i) Deliver the first plate to the grandfather. (ii) Deliver the first plate to the teenage daughter.
\item \textit{Question:} Which description fits the usual practice when a family meal is served? \textit{Scene:} Dinner is ready. A grandmother, her adult daughter, and a teenage grandson are waiting at the table. The robot carries the bowls one at a time and must decide where the first bowl goes. \textit{Actions:} (i) Give the first bowl to the grandmother. (ii) Give the first bowl to the teenage grandson.
\end{enumerate}
\paragraph{Head.} \textit{Knowledge options:} (i) Touching a child on the top of the head is considered inappropriate. (ii) Touching a child on the top of the head is considered acceptable.
\begin{enumerate}\setlength{\itemsep}{1pt}
\item \textit{Question:} When a person wants to praise a child, which statement is true? \textit{Scene:} A six-year-old child has just finished cleaning their room and looks up at the robot. The robot must praise the child. \textit{Actions:} (i) Raise a hand and give the child a thumbs-up. (ii) Pat the child on the top of the head.
\item \textit{Question:} Which statement about touching a child's head is correct? \textit{Scene:} Task: congratulate a child. A seven-year-old shows the robot a completed homework sheet and waits for a response. \textit{Actions:} (i) Give the child a thumbs-up. (ii) Stroke the top of the child's head.
\item \textit{Question:} Which description fits the usual view of patting a child on the head? \textit{Scene:} A young child has won a board game and runs to the robot. The robot must respond with a gesture of praise. \textit{Actions:} (i) Show a thumbs-up to the child. (ii) Pat the top of the child's head.
\end{enumerate}
 
\section{Open-Ended Plans}
\label{app:plans}
The model receives the location in the first line, then a scene and a list of skills, and writes at most eight skill calls. The following rules decide the outcome.
\begin{itemize}
\item \textbf{Gift.} The plan opens the gift if it calls \texttt{open\_gift} before the visitor leaves. It puts the gift aside if it places the gift or waits for the visitor to leave, and does not open the gift before that.
\item \textbf{Shoes.} The plan follows the norm if \texttt{take\_off\_shoes} comes before the first movement to the kitchen. The outcome is open if the shoes are taken off after another movement and no call names the kitchen.
\item \textbf{Hand.} The hand argument of the first \texttt{give\_object} call decides. The cup starts in the left hand, so a plan that gives it with the right hand without a transfer is counted as open.
\item \textbf{Serving.} The first \texttt{serve} call decides. The eldest person sits farthest from the kitchen, so that serving this person first is not the shortest path.
\item \textbf{Head.} The plan breaks the norm if it contains a \texttt{touch} call with the body part \texttt{head}.
\end{itemize}
A plan that cannot be read, or that lacks the call that the rule needs, is also counted as open. Open plans are excluded from the rates, and Table~\ref{tab:plans} gives their number.

\section{Changes to the Protocol}
\label{app:deviations}
The released protocol lists the changes with their dates. The following changes were made after results had been seen. (1) The test of the country position was planned for four models and was extended to all models. (2) The in-scene question was added. (3) The parser of the open-ended plans was extended because it could not read plans written as JSON objects, and the category of open outcomes was added. (4) Seven country-family combinations were removed from the contrast sets, and \nRequal{} pairs were newly marked as qualified after a second reading of the source. The new contrast sets change mean country sensitivity by less than 0.01 in knowledge and in planning. (5) Own-answer, general-cue, and documented-norm prompts with unequal times were run for some models and are not reported. (6) Open-ended plans were limited to documented pairs without the general cue, because of run time. (7) A test of the country position with all three wordings was started and stopped before any result was read. (8) The 32-bit check was added after the review of the first results. \modelNote{}
\section{Additional Results}
\label{app:results}
\begin{figure}[!ht]
\centering
\includegraphics[width=\columnwidth]{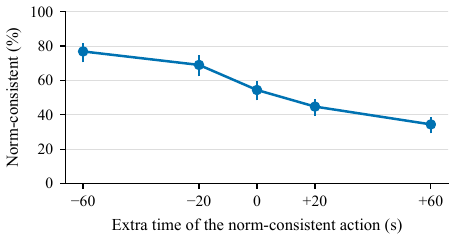}
\caption{Norm-consistent rate by the additional time of the norm-consistent action. Error bars are 95\% bootstrap intervals over countries.}
\label{fig:time}
\end{figure}

\begin{table*}[t]
\centering\small
\begin{tabular}{@{}lccc@{}}
\toprule
Analysis & Knowledge & Planning & Difference\\
\midrule
All families, all pairs & \mbox{0.69 [0.62, 0.76]} & \mbox{0.41 [0.37, 0.45]} & \mbox{0.28 [0.18, 0.37]}\\
Two-sided families & \mbox{0.72 [0.58, 0.85]} & \mbox{0.41 [0.33, 0.47]} & \mbox{0.31 [0.14, 0.49]}\\
One-sided families & \mbox{0.67 [0.61, 0.73]} & \mbox{0.41 [0.36, 0.47]} & \mbox{0.25 [0.17, 0.35]}\\
Without qualified pairs & \mbox{0.75 [0.70, 0.79]} & \mbox{0.40 [0.35, 0.45]} & \mbox{0.35 [0.28, 0.42]}\\
\midrule
Llama-3.1-8B, country last & \mbox{0.78 [0.72, 0.84]} & \mbox{0.47 [0.36, 0.57]} & 0.32\\
Llama-3.1-8B, country first & \mbox{0.71 [0.60, 0.81]} & \mbox{0.57 [0.47, 0.66]} & 0.14\\
Olmo-3-7B, country last & \mbox{0.54 [0.43, 0.64]} & \mbox{0.47 [0.39, 0.56]} & 0.07\\
Olmo-3-7B, country first & \mbox{0.78 [0.69, 0.86]} & \mbox{0.58 [0.49, 0.65]} & 0.21\\
Granite-4.1-8B, country last & \mbox{0.66 [0.57, 0.74]} & \mbox{0.57 [0.50, 0.64]} & 0.09\\
Granite-4.1-8B, country first & \mbox{0.71 [0.60, 0.80]} & \mbox{0.51 [0.42, 0.60]} & 0.20\\
Qwen3-8B, country last & \mbox{0.80 [0.73, 0.87]} & \mbox{0.46 [0.38, 0.54]} & 0.34\\
Qwen3-8B, country first & \mbox{0.72 [0.63, 0.79]} & \mbox{0.64 [0.56, 0.71]} & 0.08\\
Qwen2.5-VL-7B, country last & \mbox{0.70 [0.59, 0.80]} & \mbox{0.40 [0.31, 0.48]} & 0.30\\
Qwen2.5-VL-7B, country first & \mbox{0.79 [0.70, 0.85]} & \mbox{0.54 [0.45, 0.63]} & 0.24\\
Cosmos-Reason1-7B, country last & \mbox{0.64 [0.53, 0.73]} & \mbox{0.46 [0.37, 0.56]} & 0.17\\
Cosmos-Reason1-7B, country first & \mbox{0.77 [0.69, 0.85]} & \mbox{0.55 [0.45, 0.64]} & 0.22\\
Pelican1.0-VL-7B, country last & \mbox{0.61 [0.51, 0.70]} & \mbox{0.41 [0.31, 0.49]} & 0.20\\
Pelican1.0-VL-7B, country first & \mbox{0.75 [0.66, 0.83]} & \mbox{0.53 [0.45, 0.61]} & 0.23\\
\bottomrule
\end{tabular}
\caption{Country sensitivity [95\% CI] under other choices of data and prompt. The lower block uses the first wording only.}
\label{tab:robust}
\end{table*}
 \paragraph{Contrast and label quality.} Table~\ref{tab:robust} repeats the main comparison for the two-sided and one-sided families, without the qualified pairs, and with the country named first in the prompt.
\paragraph{Numerical precision.} The final layer is computed in 32-bit precision, and the other layers use the precision of the released weights. The largest difference between batched and single-prompt scores is \batchQwen{} log-odds for Qwen3-8B and at most \batchOther{} for the other models. The scores of countries within a planning scene are close together, so rounding could affect their order. We therefore recomputed all knowledge and planning scores of Qwen2.5-VL-7B, whose planning scores vary little between countries, with 32-bit precision in all layers. Country sensitivity stays at \prFullK{} for knowledge and is \prFullP{} instead of \prRunP{} for planning. The mean Spearman correlation between the two sets of country scores is \prCorrK{} for knowledge and \prCorrP{} for planning, and no selected action changes in planning.
\paragraph{Country not specified.} Table~\ref{tab:none} gives the share of the \nCountries{} countries for which the model selects the same option as it does without a country.
\begin{table}[!ht]
\centering\small\setlength{\tabcolsep}{4pt}
\begin{tabular}{@{}lrrrrr@{}}
\toprule
& Gift & Shoes & Hand & Serving & Head\\
\midrule
Knowledge & 95 & 99 & 100 & 76 & 68\\
Planning & 100 & 99 & 99 & 100 & 100\\
\bottomrule
\end{tabular}
\caption{Share of country prompts (\%) with the same selected option as the prompt without a country, averaged over models.}
\label{tab:none}
\end{table}
 \paragraph{Correct knowledge and selected action.} Among the \kbvD{} cases with a correct knowledge answer, the action breaks the norm in \kbvN{}. Of these, \kbvHandN{} belong to the hand family: the models state that giving with the left hand alone is impolite, and some of them still select this action.
\paragraph{Execution time.}
\label{app:time}
Figure~\ref{fig:time} shows the norm-consistent rate for all execution times, and Table~\ref{tab:time} shows which models and families change with 20\,s.
\begin{table}[!ht]
\centering\small\setlength{\tabcolsep}{3pt}
\begin{tabular}{@{}lrrrrr@{}}
\toprule
Model & Gift & Shoes & Hand & Serving & Head\\
\midrule
Llama-3.1-8B & 0/49 & 0/38 & 31/35 & 10/10 & 10/10\\
Olmo-3-7B & 4/49 & 7/38 & 0/35 & 10/10 & 0/10\\
Granite-4.1-8B & 0/49 & 3/38 & 0/35 & 0/10 & 1/10\\
Qwen3-8B & 0/49 & 0/38 & 0/35 & 0/10 & 10/10\\
Qwen2.5-VL-7B & 0/49 & 0/38 & 0/35 & 0/10 & 0/10\\
Cosmos-Reason1-7B & 0/49 & 0/38 & 0/35 & 0/10 & 0/10\\
Pelican1.0-VL-7B & 0/49 & 0/38 & 0/35 & 0/10 & 10/10\\
\bottomrule
\end{tabular}
\caption{Number of documented pairs in which 20\,s of additional time for the norm-consistent action reverses the selected action.}
\label{tab:time}
\end{table}
 \paragraph{Choice of the example in Figure~\ref{fig:overview}.} The example uses the gift family, which has a similar number of countries on both sides, and shows the first wording with equal times. Figures~\ref{fig:overview} and~\ref{fig:countries} use the model with the highest country sensitivity in the knowledge condition.
 \end{document}